\documentclass[11pt]{article}
\usepackage{float}
\usepackage[margin=1in]{geometry}
\usepackage[T1]{fontenc}
\usepackage{amsmath,amssymb,booktabs,graphicx}
\usepackage[hidelinks]{hyperref}
\newcommand{\T}{^{\mathsf T}}
\newcommand{\Frob}[1]{\lVert#1\rVert_{\mathrm F}}
\title{Effective-Weight AdamW for Shared-Input LatentMoE}
\hypersetup{pdftitle={Effective-Weight AdamW for Shared-Input LatentMoE},
  pdfauthor={Yuehu Gong, Jiashu Hou, Li Wang, Yanwei Fu}}
\author{%
  \begin{tabular}{@{}ccc@{}}
    \textbf{Yuehu Gong}\textsuperscript{1,*} &
    \textbf{Jiashu Hou}\textsuperscript{2,*} &
    \textbf{Li Wang}\textsuperscript{3,*} \\
    {\footnotesize\texttt{26210980150@m.fudan.edu.cn}} &
    {\footnotesize\texttt{jiashuhou@sjtu.edu.cn}} &
    {\footnotesize\texttt{26213050052@m.fudan.edu.cn}}
  \end{tabular}\\[6pt]
  \begin{tabular}{@{}c@{}}
    \textbf{Yanwei Fu}\textsuperscript{1,2,$\dagger$} \\
    {\footnotesize\texttt{yanweifu@fudan.edu.cn}}
  \end{tabular}\\[6pt]
  {\small \textsuperscript{1}School of Data Science, Fudan University, Shanghai, China}\\
  {\small \textsuperscript{2}Shanghai Innovation Institute, Shanghai, China}\\
  {\small \textsuperscript{3}Fudan University, Shanghai, China}\\[3pt]
  {\footnotesize \textsuperscript{*}These authors contributed equally. \quad \textsuperscript{$\dagger$}Corresponding author.}}
\date{December 5, 2026}
\IfFileExists{result_macros.tex}{\newcommand{\abstractresult}{The mean held-out NLL on the 10.71M-parameter model at 120M tokens is 4.15236 for factor AdamW and 4.12404 for effective-weight AdamW. The three-seed paired difference is -0.02833 nats/token (95\% interval \([-0.04237,-0.01428]\)).}
}{
  \newcommand{\abstractresult}{The pretraining comparison is in progress.}
}
\begin{document}
\maketitle

\begin{abstract}
Latent mixture-of-experts layers use one down-projection across all routed
experts. Applying AdamW to the factors makes the update depend on the latent
coordinate system. We adapt LoRA-Pro to the shared input product by projecting
the loss gradient jointly, applying Adam in effective-weight coordinates, and
jointly fitting the Adam direction with a single update to the shared
projection. We give the conditions for invariance to latent basis changes and
evaluate the method against factor AdamW under matched pretraining budgets.
\abstractresult{}
On four zero-shot commonsense tasks, the equal-weight mean is 30.23\% for
factor AdamW and 30.32\% for effective-weight AdamW, with a paired interval
spanning zero. Larger-model evidence consists of same-hardware systems
measurements.
\end{abstract}

\section{Shared input factors}

In LatentMoE~\cite{elango2026latentmoeoptimalaccuracyflop}, a full-width router
selects experts for a representation \(x\), and each selected expert consumes
\(Dx\). For expert \(i\), let \(A_i\) be its input matrix and \(W_i=A_iD\) its
effective weight, with \(A_i\in\mathbb R^{m\times r}\) and
\(D\in\mathbb R^{r\times d}\). The two input branches of SwiGLU are stacked in
\(A_i\). The output branch, router, and attention use identical updates in our
two methods. The input products remain unchanged under
\(A_i\mapsto A_iS,\ D\mapsto S^{-1}D\) for invertible \(S\), but factor AdamW
applies coordinatewise operations in the transformed system. We ask whether
applying Adam to directions in the fixed effective-weight coordinates improves
held-out loss on the same shared architecture.

\section{Joint projection and Adam readout}

Stack all \(A_i\) row-wise into \(A\), and similarly stack the weights and their
loss gradients into \(W\) and \(G\). At full-rank factors the set of first-order
updates is
\[
\mathcal T_{A,D}=\{ZD+AU\}.
\]
This space encodes the shared constraint through a single \(U\). Let
\(K=A\T A=\sum_i A_i\T A_i\) and \(C=DD\T\). The orthogonal projection is
\[
\Pi_{A,D}(G)=P_A G+G P_D-P_A G P_D,\qquad
P_A=A K^{-1}A\T,\quad P_D=D\T C^{-1}D.
\]
Indeed, its residual is \((I-P_A)G(I-P_D)\), which is orthogonal to both
\(ZD\) and \(AU\). The projector depends only on the two subspaces.

We calculate the projection without forming the full loss gradient \(G\)
from token activations. The ordinary backward pass gives
\(g_i=G_iD\T\) and \(g_D=\sum_i A_i\T G_i\). Define
\[
T=K^{-1}g_D,\qquad J=TD\T C^{-1},\qquad
Q_i=g_i C^{-1}D + A_i(T-JD).
\]
The \(Q_i\) are the blocks of \(\Pi_{A,D}(G)\).
Following LoRA-Pro Algorithm 2~\cite{wang2025loraprolowrankadaptersproperly},
we accumulate first and second moments of \(Q_i\) entrywise in \(W_i\)
coordinates and read out
\[
M_i\gets\beta_1 M_i+(1-\beta_1)Q_i,\qquad
V_i\gets\beta_2 V_i+(1-\beta_2)Q_i^{\odot2},\qquad
H_i=\frac{M_i/(1-\beta_1^t)}
          {\sqrt{V_i/(1-\beta_2^t)}+\epsilon}.
\]
The elementwise readout can leave \(\mathcal T_{A,D}\). We project \(H\)
using the same solver with \(p_i=H_iD\T\) and \(p_D=\sum_i A_i\T H_i\).
Writing \(T_H=K^{-1}p_D,\ J_H=T_HD\T C^{-1}\), the factor directions that
implement the projected readout have the form
\[
Z_i=p_iC^{-1}-A_iJ_H-A_iX,\qquad U=T_H+XD.
\]
Our primary implementation selects \(X\) by minimizing
\(\sum_i\Frob{Z_i-p_i}^2+\Frob{U-p_D}^2\). The normal equation reduces to
\(KX+XC=-T_HD\T\), the Sylvester rule of Algorithm 2 with unit product
scaling. We solve it by diagonalizing the two symmetric rank-space Gram
matrices. The factor update is \(A_i^+=A_i-\eta Z_i\) and \(D^+=D-\eta U\).

\paragraph{Basis changes.}
At a fixed effective model and matched moment histories, either choice of
\(X\) yields the same first-order update \(-\eta\Pi_{A,D}(H)\).
The finite product adds \(\eta^2 Z_iU\). The Sylvester rule is equivariant
under orthogonal changes of basis, and it can change the cross term under
a general invertible change of basis. For \(X=0\), the directions transform
as \(Z_i\mapsto Z_iS,\ U\mapsto S^{-1}U\), guaranteeing the same finite
product in exact arithmetic. We evaluate the Sylvester rule in pretraining
and use \(X=0\) for the separate finite-step invariance check. Independent
double-precision checks use explicit dense projectors, PyTorch AdamW
with zero decay, and least squares in the null space of the factor
parameterization. The deployed A800 CPU check gives a maximum relative
effective-step discrepancy of \(3.57\times10^{-14}\).

\paragraph{Cost.}
The two moment buffers contain \(2Emd\) FP32 values per layer for \(E\)
experts. Factor AdamW instead stores \(2(Emr+rd)\) moment values.
The additional dense products in the optimizer cost \(O(Emdr)\) per
layer and step, with rank-space solves accounted for separately.
One dense working tensor per layer is reused for \(Q\) and \(H\).
The small model has 96 MiB of persistent input optimizer moments under
effective-weight AdamW and 24.75 MiB under factor AdamW. These numbers
measure moment storage, while the measured peak includes the model and
the training computation.

\section{Experimental protocol}

\paragraph{Pretraining.}
Throughout the experiments, we denote the factor AdamW baseline by \textbf{A}
and effective-weight AdamW by \textbf{F} (matching the labels in
Figure~\ref{fig:curves} and the tables below). Both arms use the same
10,711,040-parameter decoder with six layers,
\(d=256\), input and output latent dimensions of 64, and 16 SwiGLU
experts with top-4 routing. We pretrain on a fixed FineWeb-Edu~\cite{penedo2024finewebdatasetsdecantingweb}
sample-10BT stream with a 16,384-token byte BPE vocabulary. The global batch
is \(32\) sequences of \(512\) tokens and the horizon is 7,325 updates
(120,012,800 prediction positions). The fixed training split contains
120,001,123 token IDs. The deterministic shuffle visits 234,377 complete
sequences before wrapping for the last 23 sequences. Both input optimizers use
\((\beta_1,\beta_2)=(0.9,0.95)\), \(\epsilon=10^{-8}\), zero input decay,
and unclipped input gradients. All other parameters use the same AdamW
implementation~\cite{loshchilov2019decoupledweightdecayregularization},
clipping at 1.0 and applying selective decoupled decay of 0.1.
The shared schedule warms up linearly for 100 updates before reaching
\(10^{-3}\) multiplied by the selected input rate. The backbone uses
the base schedule for both arms.

We select separate multipliers from
\(\{1/64,1/16,1/4,1,4\}\) at the full token budget, using seed 0 and
512 development sequences. We then evaluate seeds 41--43 on the same 1,024
held-out sequences. The split and tokenization are fixed across methods
and all choices use development NLL only. Seed-paired differences are
computed against the archived A outcomes when the recipe and data match.
Replays of the locked A runs produce checkpoints for the downstream
comparison. We record their losses and software environments separately.

\paragraph{Timing.}
For \(32\times512\), one physical card runs both methods after a 20-update
warm-up, timing the following 120 complete updates. We also time a
396,345,152-parameter model at the Spectral Control architecture and
\(512\times2048\) global batch using eight A800s. Matched synthetic tokens
and the uncompiled, replicated data-parallel implementation isolate the
cost of the full step in that runner. We time two complete updates per
method after one warm-up. Neither systems comparison is used to select a
learning rate.

\paragraph{Commonsense benchmarks.}
We use the four tasks named in the LatentMoE study and give each task
equal weight in their mean. RACE~\cite{lai2017racelargescalereadingcomprehension}
scores every test question in the high and middle splits, with
question-weighted pooling. ARC-Challenge~\cite{clark2018thinksolvedquestionanswering}
uses test, and HellaSwag~\cite{zellers2019hellaswagmachinereallyfinish}
and WinoGrande~\cite{sakaguchi2019winograndeadversarialwinogradschema} use their public labelled validation
splits. The protocol is zero-shot continuation likelihood with a
512-token context, using character-length normalized likelihood for
ARC-Challenge and HellaSwag, and accuracy for RACE and WinoGrande. We
use \href{https://github.com/EleutherAI/lm-evaluation-harness/tree/v0.4.9.2}{LM Evaluation Harness v0.4.9.2}
with the original task definitions
for ARC-Challenge, HellaSwag, and WinoGrande; the RACE all-question
configuration is specified above. The NVIDIA paper identifies the
tasks in Tables 3 and 4 and leaves per-task settings unspecified.
We report truncation rates and use matching item outputs for all pairs.

\section{Results}

\IfFileExists{training_results.tex}{\begin{table}[H]
\centering
\small
\caption{Full-budget development NLL at seed 0.}
\label{tab:develop}
\begin{tabular}{lrr}
\toprule
Input LR multiplier & A & F\\
\midrule
0.015625 & 4.22334 & 4.19984\\
0.0625 & 4.20824 & 4.16177\\
0.25 & 4.13886 & 4.05634\\
1 & 4.04465 & 4.00587\\
4 & 4.10694 & 4.08098\\
\bottomrule
\end{tabular}
\end{table}

The locked multipliers are 1 for A and 1 for F. F has 0.02833 lower mean held-out NLL across the three training seeds. The paired 95\% \(t\)-interval for F minus A is \([-0.04237,-0.01428]\) nats/token.
The archived A run and F use different hardware or software on some seeds. Isolated systems timings are reported from same-card measurements.
Using the A checkpoints trained for downstream evaluation, the A mean is 4.15422 and F minus A is -0.03018 (paired 95\% interval \([-0.03580,-0.02456]\)). The initial model hash matches within each trained pair.
\begin{table}[H]
\centering
\small
\caption{Held-out NLL in nats/token by training seed.}
\label{tab:holdout}
\begin{tabular}{lrrr}
\toprule
Seed & A & F & F minus A\\
\midrule
41 & 4.15396 & 4.12573 & -0.02823\\
42 & 4.15745 & 4.12343 & -0.03403\\
43 & 4.14568 & 4.12296 & -0.02272\\
Mean & 4.15236 & 4.12404 & -0.02833\\
\bottomrule
\end{tabular}
\end{table}

}{
  The full-budget A/F confirmation results are pending.
}
\IfFileExists{training_curve.pdf}{
  \begin{figure}[H]
    \centering
    \includegraphics[width=.94\linewidth]{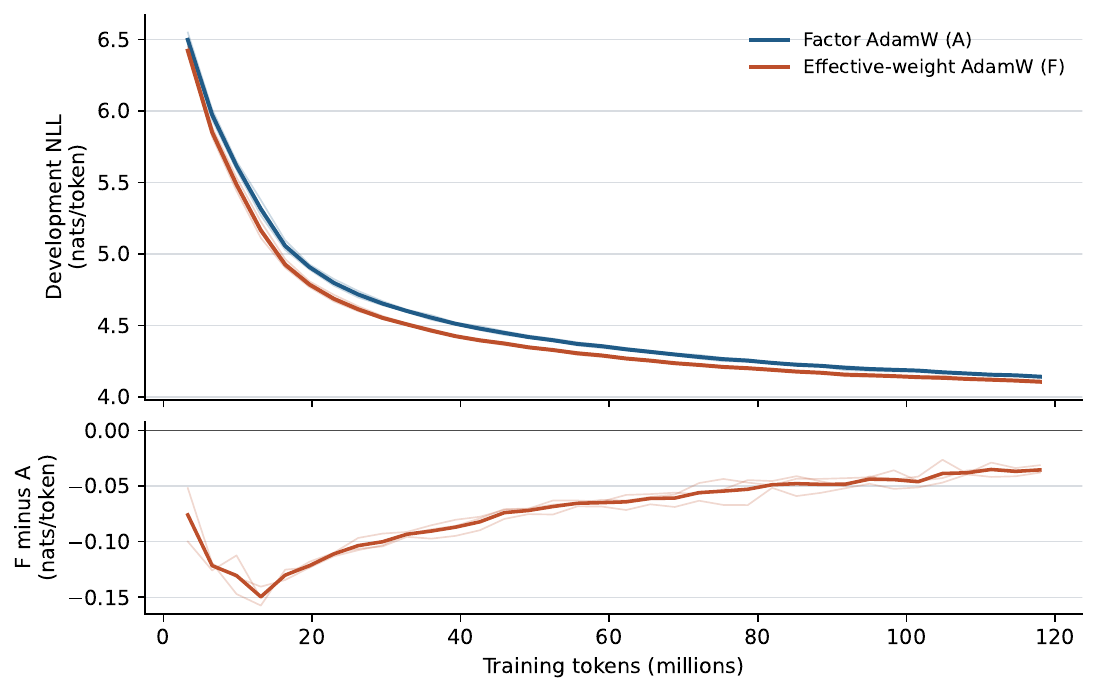}
    \caption{Development NLL on the 128-sequence monitoring subset.
    Solid lines average the three training seeds, with individual seeds
    shown in lighter colors. The baseline curves use the archived A runs.}
    \label{fig:curves}
  \end{figure}
}{}
\IfFileExists{system_results.tex}{\begin{table}[H]
\centering
\small
\caption{Same-card BF16 systems measurements. Full-step time includes forward, backward and input loading. Solve time includes both linear fits and Sylvester, measured on the stream.}
\label{tab:systems}
\begin{tabular}{lrrrrr}
\toprule
Setting & ktok/s & Step ms & Optim. ms & Solve ms & Peak MiB\\
\midrule
A6000, 32$\times$512, A & 27.59 & 593.76 & 1.76 & 0.00 & 7961.8\\
A6000, 32$\times$512, F & 27.46 & 596.73 & 30.17 & 23.08 & 8092.8\\
\bottomrule
\end{tabular}
\end{table}
}{}
\IfFileExists{spectron_results.tex}{\begin{table}[H]
\centering
\small
\caption{396M throughput probe on eight A800s. The global batch is 512 by 2,048. One warm-up is followed by two timed updates with synthetic tokens and replicated data parallelism. Peak is the maximum per device.}
\label{tab:spectron-timing}
\begin{tabular}{lrrrr}
\toprule
Method & Step s & Optim. s & Tokens/s & Peak MiB\\
\midrule
A & 452.03 & 0.011 & 2319.7 & 44874.9\\
F & 452.49 & 0.363 & 2317.3 & 49966.4\\
\bottomrule
\end{tabular}
\end{table}
}{}
\IfFileExists{downstream_results.tex}{\begin{table}[H]
\centering
\small
\caption{Commonsense accuracy in percent. Task intervals pair questions, clustering RACE by article, conditional on the three trained pairs. The four-task mean intervals pair training seeds. Truncation is the fraction of questions with at least one clipped scoring request.}
\label{tab:commonsense}
\begin{tabular}{lrrrrrr}
\toprule
Task & Questions & A & F & F minus A & 95\% interval & Truncated \%\\
\midrule
RACE (pooled) & 4934 & 23.64 & 23.49 & -0.15 & [-0.69, +0.36] & 14.1\\
RACE-H & 3498 & 22.91 & 22.84 & -0.07 & [-0.63, +0.49] & 19.1\\
RACE-M & 1436 & 25.42 & 25.07 & -0.35 & [-1.47, +0.75] & 2.0\\
ARC-Challenge & 1172 & 20.96 & 20.71 & -0.26 & [-1.28, +0.68] & 0.0\\
HellaSwag & 10042 & 26.53 & 26.77 & +0.24 & [-0.08, +0.56] & 0.0\\
WinoGrande & 1267 & 49.80 & 50.33 & +0.53 & [-1.29, +2.32] & 0.0\\
Four-task mean & -- & 30.23 & 30.32 & +0.09 & [-0.42, +0.60] & --\\
\bottomrule
\end{tabular}
\end{table}
}{
  The downstream confirmation with the locked checkpoints is pending.
}

\section{Scope}

The held-out NLL improvement is consistent across the three seeds at this
width and token budget. Commonsense scores are within roughly four
percentage points of uniform guessing, and all task intervals include
zero. In RACE, 698 out of 4,934 questions have a truncated scoring request.
The larger-model timing uses two measured synthetic-token updates per arm.
On eight A800s, the effective-weight optimizer adds 4.97 GiB to the
maximum device allocation. Spectral Control for
LatentMoE~\cite{ahmed2026spectralcontrollatentmoe} reports quality on FineWeb
with Muon-based comparisons. Quality at that model scale and training
horizon remains unmeasured for this A/F pair.

\bibliographystyle{unsrt}
\bibliography{references}
\end{document}